\pdfoutput=1
\documentclass[10pt,twocolumn]{article}
\usepackage[margin=0.75in,columnsep=0.25in]{geometry}
\usepackage[skip=5.5pt plus 2pt,indent=0pt]{parskip}
\usepackage{graphicx,enumitem,booktabs,tabularx}
\usepackage{xurl}
\usepackage{authblk}

\usepackage{xcolor}
\definecolor{gridnavy}{HTML}{1B365D}
\definecolor{gridblue}{HTML}{306A9E}
\definecolor{gridorange}{HTML}{E0842B}
\definecolor{gridbg}{HTML}{F4F7FA}
\usepackage[colorlinks=true,linkcolor=gridnavy,citecolor=gridblue,urlcolor=gridblue]{hyperref}
\usepackage{dblfloatfix}
\usepackage[skins]{tcolorbox}

\setlist{nosep,leftmargin=1.2em}
\setlist[itemize]{before=\footnotesize}

\title{What Can Be Built with Grid Foundation Models?\\Early Ideas from the GridFM Challenge}
\author[1,2]{Alban Puech\thanks{Equal contribution. Contact: \href{mailto:apu@zurich.ibm.com}{\nolinkurl{apu@zurich.ibm.com}}.}}
\author[3,4]{Carmine Delle Femine\thanks{Individual section contributor. Authors of individual competition entries are listed in the order in which their sections appear in the paper, not by relative contribution, and are responsible only for the correctness of their respective section.}}
\author[3]{Leire Garin Atxaga\textsuperscript{\dag}}
\author[3]{Asier Diaz-Iglesias\textsuperscript{\dag}}
\author[3]{Juan Pablo Maroto Herrera\textsuperscript{\dag}}
\author[3]{Ane Miren Florez-Tapia\textsuperscript{\dag}}
\author[3]{Marco Quartulli\textsuperscript{\dag}}
\author[4]{Izaro Goienetxea Urkizu\textsuperscript{\dag}}
\author[5]{Weijie Xia\textsuperscript{\dag}}
\author[6]{Bassant Elsisi\textsuperscript{\dag}}
\author[7,8]{Ander Martinez Alonso\textsuperscript{\dag}}
\author[7]{Evgenii Genov\textsuperscript{\dag}}
\author[7,9]{R\'emy Cleenwerck\textsuperscript{\dag}}
\author[10]{Zihao Li\textsuperscript{\dag}}
\author[10]{Jingrui He\textsuperscript{\dag}}
\author[5]{Olayiwola Arowolo}
\author[11]{Tiago Soares}
\author[12]{Elissaios Sarmas}
\author[13]{Fran\c{c}ois Mirall\`es}
\author[14]{Florian D\"orfler}
\author[2]{Gabriela Hug}
\author[1]{Thomas Brunschwiler\textsuperscript{*}}
\author[15]{Hendrik~F.~Hamann\textsuperscript{*}}
\affil[1]{IBM Research}
\affil[2]{Power Systems Laboratory, ETH Zurich, Switzerland}
\affil[3]{Vicomtech, Basque Research and Technology Alliance (BRTA), Spain}
\affil[4]{University of the Basque Country, Spain}
\affil[5]{Intelligent Electrical Power Grids (IEPG) Group, Delft University of Technology, Delft, 2628 CD, Netherlands}
\affil[6]{University of Houston, USA}
\affil[7]{EVERGi, Vrije Universiteit Brussel, Belgium}
\affil[8]{DTU Wind and Energy Systems, Technical University of Denmark, Denmark}
\affil[9]{EnSy/Lemcko, Ghent University, Belgium}
\affil[10]{University of Illinois Urbana-Champaign, Champaign, 61820, IL, USA}
\affil[11]{INESC TEC and Faculty of Engineering, University of Porto (FEUP), Portugal}
\affil[12]{Energy Policy Unit (EPU-NTUA), School of Electrical and Computer Engineering, National Technical University of Athens, Greece}
\affil[13]{Hydro-Qu\'ebec Research Institute, Canada}
\affil[14]{Automatic Control Laboratory, ETH Zurich, Switzerland}
\affil[15]{Stony Brook University and Brookhaven National Laboratory, USA}
\date{}

\begin{document}
\maketitle

\begin{tcolorbox}[
  enhanced,
  colback=gridbg,
  colframe=gridblue!40,
  borderline west={2.5pt}{0pt}{gridblue},
  boxrule=0.5pt,
  arc=3pt,
  left=8pt,
  right=8pt,
  top=7pt,
  bottom=7pt,
  before skip=0pt,
  after skip=10pt
]
{\small\bfseries\color{gridnavy} Abstract}\par\vspace{3pt}
\small
What can be built with grid foundation models beyond emulating classical power-flow solvers?
The 2026 GridFM Challenge\footnotemark{} invited the community to explore this question using GENCO and the OpenGridFM framework, attracting 36 open-source submissions.
We summarize the breadth of these entries and examine five early application workflows spanning planning, operations, distribution grids, inverse problems, and markets, highlighting the potential advantages of each approach over classical methods and the evidence still needed to establish them.
\end{tcolorbox}
\footnotetext{\url{https://huggingface.co/spaces/gridfm/genco-challenge}}

\section{Introduction}
\label{sec:intro}

\begin{figure*}[t!]
  \centering
  \begin{minipage}[c]{0.43\textwidth}
    \centering
    \includegraphics[width=\textwidth]{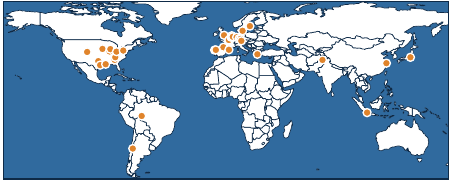}
  \end{minipage}\hfill
  \begin{minipage}[c]{0.55\textwidth}
    \centering
    \includegraphics[width=\textwidth]{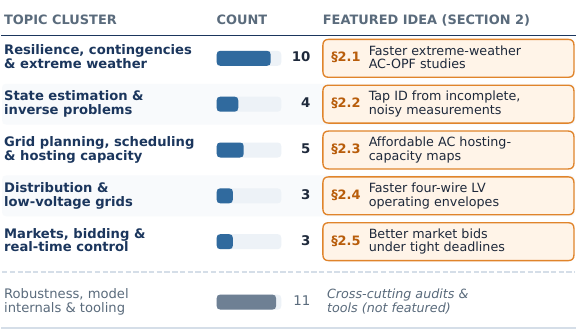}
  \end{minipage}\\[0.35em]
  \begin{minipage}[t]{0.43\textwidth}
    \centering
    {\footnotesize (a) Geographic distribution of participants.}
  \end{minipage}\hfill
  \begin{minipage}[t]{0.55\textwidth}
    \centering
    {\footnotesize (b) Breakdown of all 36 submissions across six clusters.}
  \end{minipage}
  \caption{Overview of the 36 submissions to the GridFM Challenge with GENCO. (a)~Locations of participating teams and individuals. (b)~Distribution of entries across five application clusters and one cross-cutting cluster on robustness, model internals, and tooling, showing the featured idea and intended benefit examined in each subsection of Section~\ref{sec:ideas}.}
  \label{fig:overview}
\end{figure*}

Power systems are facing increasing complexity and uncertainty, driving a collective effort to build a shared, physics-grounded AI foundation for the electric grid~\cite{hamann2024foundation}.
Through GridFM.org,\footnote{\url{https://gridfm.org/}} utilities, system operators, universities, national laboratories, and technology companies are collaborating to move beyond isolated, task-specific surrogates toward reusable models trained on diverse grid data to capture network structure, operating conditions, and physical constraints across planning and operations.
By substantially reducing the computational cost of grid analysis, grid foundation models could enable a transition from scenario-poor to scenario-rich planning and operations, providing greater visibility into grid behavior under uncertainty.
A central component of this ecosystem is being developed through the open-source LF Energy OpenGridFM project, which provides a scalable data-generation toolkit (\texttt{GridFM-datakit}~\cite{puech2025gridfmdatakit}), a low-code modeling stack (\texttt{GridFM-graphkit}), curated open datasets, and GENCO~\cite{genco}, a unified neural solver supporting AC power flow (AC-PF), AC optimal power flow (AC-OPF), and state estimation (SE).

\paragraph{The GridFM Challenge.}
With these foundations in place, a key question is what can be built with grid foundation models beyond simply emulating classical solvers.
Showing practical value requires moving from benchmark accuracy on steady-state calculations to downstream grid workflows where a foundation model can reduce the computational cost of repeated studies, improve decision quality under tight deadlines, or enable previously computationally prohibitive analyses.
To explore this question, we organized the \href{https://huggingface.co/spaces/gridfm/genco-challenge}{GridFM Challenge} for the 2026 GridFM conference in Porto,\footnote{\url{https://gridfm.org/porto/}} inviting the community to build any application of their choice around GENCO and the OpenGridFM framework.
Participants published their entries and code openly for evaluation by a jury drawn from the GridFM community\footnote{The jury members were Thomas Brunschwiler (IBM Research), Elissaios Sarmas (National Technical University of Athens), Olayiwola Arowolo (Delft University of Technology), Hendrik F.\ Hamann (Stony Brook University and Brookhaven National Laboratory), Fran\c{c}ois Mirall\`es (Hydro-Qu\'ebec), Tiago Soares (INESC TEC), and Alban Puech (IBM Research and ETH Zurich).} across five criteria---originality and impact, technical quality, exploration and extension of GENCO, communication, and open science and reproducibility---with a US\$1,000 grand prize sponsored by GridFM.org awarded to the winning team (see Appendix~\ref{app:challenge} for operational details and lessons learnt from running the challenge).

\paragraph{What the community built.}
The challenge attracted 36 open-source submissions from teams and individuals across North and South America, Europe, and Asia (Figure~\ref{fig:overview}a), spanning a wide range of power-system problems and technical approaches.
Grouping these entries by their primary focus reveals six clusters (Figure~\ref{fig:overview}b): five application areas---resilience, contingencies, and extreme weather; state estimation and inverse problems; grid planning, scheduling, and hosting capacity; distribution and low-voltage grids; and markets, bidding, and real-time control---together with a sixth cluster on robustness, model internals, and tooling.
Entries in this sixth cluster probe what GENCO learns, under which conditions its predictions become unreliable, and how to verify or calibrate its outputs, addressing questions that cut across every application domain.

Section~\ref{sec:ideas} examines one early idea from each of the five application clusters to illustrate the distinct ways teams are attempting to exploit grid foundation models.
Three workflows aim to lower the computational cost of large, repeated studies: computing AC-OPF dispatches across extreme-weather scenarios (Section~\ref{sec:s20}), mapping AC hosting capacity for new data-center loads across candidate buses (Section~\ref{sec:s09}), and setting hourly dynamic operating envelopes for households on four-wire low-voltage feeders (Section~\ref{sec:s13}).
The remaining two workflows aim to improve robustness or decision quality: identifying transformer tap positions from incomplete and corrupted measurements (Section~\ref{sec:s12}) and evaluating far more scenarios before a market-bidding deadline (Section~\ref{sec:s06}).
Across all five sections, these workflows are presented as early ideas rather than finished results.
Substantial work remains to establish where they deliver a clear practical advantage over classical approaches, including testing on more realistic, non-synthetic grids, comparing against strong and fair classical baselines, and measuring end-to-end runtimes on comparable hardware.
Each section therefore pairs what was built with a candid assessment of the evidence so far and what is still needed to demonstrate its benefit.

\section{The ideas}
\label{sec:ideas}

All challenge submissions are publicly available at \href{https://huggingface.co/spaces/gridfm/genco-challenge/discussions}{\nolinkurl{huggingface.co/spaces/gridfm/genco-challenge/discussions}}.

\subsection{Faster extreme-weather AC-OPF studies of a transmission grid}
\label{sec:s20}
\emph{Carmine Delle Femine (Vicomtech, BRTA; University of the Basque Country), Leire Garin Atxaga, Asier Diaz-Iglesias, Juan Pablo Maroto Herrera, Ane Miren Florez-Tapia, Marco Quartulli (Vicomtech, BRTA), and Izaro Goienetxea Urkizu (University of the Basque Country)}

\begin{figure}[t]
  \centering
  \includegraphics[width=\columnwidth]{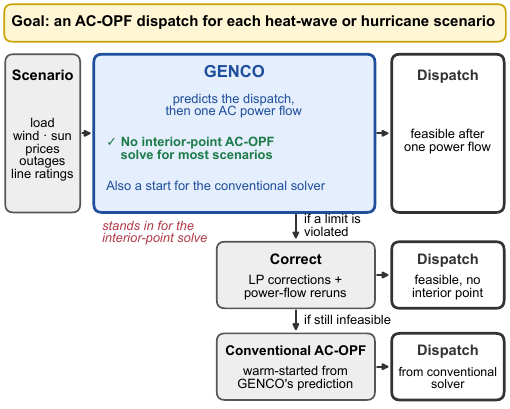}
  \caption{Proposed workflow. For each scenario, GENCO predicts the AC-OPF dispatch, followed by one AC power flow. If a limit is violated, linear-program corrections follow; if the dispatch is still infeasible, a conventional AC-OPF is solved from GENCO's prediction.}
  \label{fig:wf20}
\end{figure}

\paragraph{Idea.}
It is proposed to use GENCO~\cite{genco} to predict the AC-OPF dispatch of heat-wave and hurricane scenarios in a single forward pass, so that most scenarios need no interior-point AC-OPF solve.
For the remaining scenarios, in which the predicted dispatch still violates a limit of the grid after a physics-based correction, the prediction is used as the starting point of a conventional AC-OPF solver.
Avoiding these interior-point solves matters because studying how a transmission grid copes with a heat wave or a hurricane means evaluating many scenarios, each with different load, wind and solar output, line ratings and available units, and each requiring a new AC-OPF solve, classically by an interior-point method, to find the cheapest dispatch that respects every voltage, line and unit limit.
Figure~\ref{fig:wf20} shows the workflow.
For each scenario, GENCO predicts the dispatch in one forward pass, and, because the raw prediction does not exactly balance power, one AC power flow is solved from its unit set-points (blue box); if every limit is then respected, this is the dispatch (first row).
If a line or voltage limit is still violated, the dispatch is corrected: a small linear program finds the smallest change of set-points that removes the violation, and the AC power flow is rerun, repeatedly if needed (second row).
If the dispatch is still infeasible, a conventional interior-point AC-OPF is solved, warm-started from GENCO's prediction (third row); if the solver fails to identify a feasible solution, no dispatch is reported.

\paragraph{Potential benefit compared to the classical approach.}
Compared with the classical approach, the proposed workflow replaces the interior-point AC-OPF solve of a scenario by the first two rows of Figure~\ref{fig:wf20} whenever they give a feasible dispatch, and starts the remaining solves from GENCO's prediction, which could shorten them.
The linear-program reruns and the conventional AC-OPF solves are needed only when GENCO's prediction violates a limit, so if the predictions become more accurate, fewer scenarios would need them, and the cost per scenario would approach that of the forward pass and the single power flow.

\paragraph{Evidence so far and what must be improved.}
So far, on the synthetic 2{,}000-bus Texas grid~\cite{birchfield2017synthetic}, the workflow needs no interior-point AC-OPF solve for 97.0\% of 1{,}484 heat-dome and 92.1\% of 1{,}149 hurricane test scenarios, at a median operating cost 0.27\% and 0.73\% above the reference AC-OPF solution; the model and its settings were chosen after seeing these test sets.
The computational cost of each scenario depends on the row at which it stops: the first row takes 0.5\,s on two CPU cores, against a median of 1.8\,s for the whole workflow on a 200-scenario benchmark on the same hardware; the second row adds the linear-program reruns; and in the third row the interior-point AC-OPF solve is not avoided, so the earlier steps are an added cost unless the warm start shortens the solve enough.
As a preliminary runtime comparison, since it depends on the solver and its implementation, a tuned interior-point solver takes a median of 2.0\,s on the same benchmark and hardware, against 1.8\,s for the workflow; this is a first step, and the pipeline built with GENCO leaves room for improvement, since the median of the workflow is still well above the time it takes when GENCO's prediction needs no correction (first row of Figure~\ref{fig:wf20}).

\paragraph{Links.}
\begin{itemize}
  \item Submission: \href{https://huggingface.co/spaces/gridfm/genco-challenge/discussions/20}{\nolinkurl{huggingface.co/spaces/gridfm/genco-challenge/discussions/20}}
  \item App and code: \href{https://huggingface.co/spaces/cardef/grid-lab}{\nolinkurl{huggingface.co/spaces/cardef/grid-lab}}
  \item Fine-tuned model: \href{https://huggingface.co/cardef/genco-small-texas}{\nolinkurl{huggingface.co/cardef/genco-small-texas}}
  \item Dataset: \href{https://huggingface.co/datasets/cardef/grid-lab-whatifs}{\nolinkurl{huggingface.co/datasets/cardef/grid-lab-whatifs}}
\end{itemize}

\subsection{Identifying transformer tap positions from incomplete and partly wrong measurements}
\label{sec:s12}
\emph{Weijie Xia (Delft University of Technology)}

\begin{figure}[t]
  \centering
  \includegraphics[width=\columnwidth]{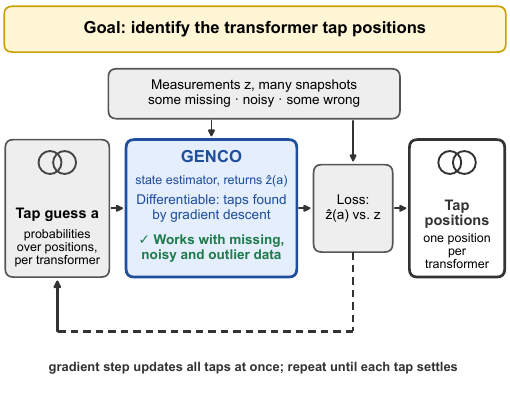}
  \caption{Proposed workflow. The tap guess gives each transformer a probability for each of its positions. GENCO, fine-tuned as a state estimator and then kept fixed, estimates the grid state from the measurements for these taps, and a loss compares the estimated values of the measured quantities with the measurements. A gradient step through GENCO changes all tap probabilities at once, and the loop repeats until each transformer settles on one position.}
  \label{fig:wf12}
\end{figure}

\paragraph{Idea.}
Transformers change their voltage ratio in steps, called tap positions.
The tap positions recorded by grid operators are often wrong, because of outdated records, missed manual updates, or incorrect conversions from step to ratio.
A wrong tap gives a wrong model of the network, and so wrong power flow, optimal power flow and state estimation results.
Although the true transformer tap positions are unknown, their effects are implicitly encoded in the grid measurements.
Correct tap positions should therefore produce a network model whose estimated states are consistent with the observed measurements.
Conventional approaches typically rely on weighted least-squares state estimation~\cite{teixeira1992tap}, which can be sensitive to erroneous measurements and may suffer from reduced observability when measurements are missing.
These challenges become particularly significant under noisy and incomplete measurement conditions.
It is proposed to use GENCO~\cite{genco}, fine-tuned as a state estimator on missing, noisy and wrong measurements, to estimate the state for a given setting of the taps, so that the taps can be found by gradient descent through GENCO.
Figure~\ref{fig:wf12} shows the workflow.
Its input is a set of measurements of many snapshots of the grid, with different loads and generation but the same taps (top box).
The tap guess gives each transformer a probability for each of its possible positions, and so an average tap ratio, from which the model of the network is built (left box).
GENCO, fine-tuned once and then kept fixed, estimates the state of the grid in each snapshot from the measurements and this model of the network (blue box).
The loss quantifies the discrepancy between the estimated and observed measurements over all snapshots, while limiting the weight of outliers (loss box).
A gradient step through GENCO then changes the tap probabilities of all transformers at once to lower this loss; the step is repeated, with the probabilities pushed more and more towards a single position, until each transformer settles on one position (dashed loop), which is its identified tap (right box).

\paragraph{Potential benefit compared to the classical approach.}
Unlike weighted-least-squares estimation~\cite{teixeira1992tap} of taps and state together, the proposed workflow splits the problem: GENCO estimates the state for a given tap setting, and a gradient search through GENCO updates the taps.
This could let the taps be identified when measurements are missing or wrong, because GENCO may still provide sufficiently accurate state estimates from such measurements, and so a useful tap update.

\paragraph{Evidence so far and what must be improved.}
So far the workflow has been shown to identify the taps on the IEEE 57-bus grid~\cite{babaeinejadsarookolaee2019pglib}, which has 15 transformers: with 5 to 30\% of each measurement group missing, 2\% noise and 10\% outliers, it finds the true position of all 15 transformers in all 40 runs, initialized with 10 incorrect tap settings, with deviations of up to 16 tap positions.
This result depends on how accurate GENCO's state estimate is under such measurements: the checkpoint before fine-tuning finds only 0 to 2 of the 15 taps.
No comparison with the classical approach has been made yet: to show a benefit, the workflow should next be run against weighted-least-squares estimation of taps and state on the same measurements, and tested on other tap settings and grids, since these results come from a single true tap setting, the one GENCO was fine-tuned on.

\paragraph{Links.}
\begin{itemize}
  \item Submission: \href{https://huggingface.co/spaces/gridfm/genco-challenge/discussions/12}{\nolinkurl{huggingface.co/spaces/gridfm/genco-challenge/discussions/12}}
  \item Code: \href{https://github.com/xiaweijie1996/gridfm-graphkit-weijie/tree/main/weijie_challenge}{\nolinkurl{github.com/xiaweijie1996/gridfm-graphkit-weijie}}
  \item Starting model: \href{https://huggingface.co/gridfm/genco-pf-datakit}{\nolinkurl{huggingface.co/gridfm/genco-pf-datakit}}
  \item Dataset: \href{https://huggingface.co/datasets/gridfm/pf_small_case57_ieee}{\nolinkurl{huggingface.co/datasets/gridfm/pf_small_case57_ieee}}
\end{itemize}

\subsection{Faster AC hosting-capacity maps for data centers}
\label{sec:s09}
\emph{Bassant Elsisi (University of Houston)}

\begin{figure}[t]
  \centering
  \includegraphics[width=\columnwidth]{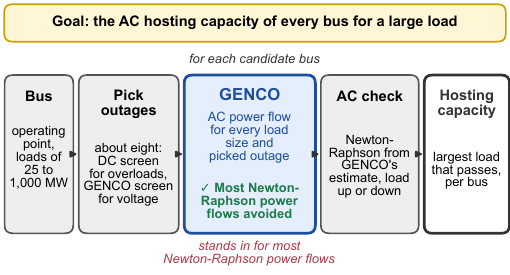}
  \caption{Proposed workflow, run for each candidate bus. A few outages are picked. GENCO predicts the AC power-flow solution for every load size under these outages and gives a first estimate of the hosting capacity. Newton-Raphson power flows, started from this estimate, move the load up or down until the largest size that passes is found.}
  \label{fig:wf09}
\end{figure}

\paragraph{Idea.}
Requests to connect large loads, including data centers, are growing quickly, and each requires a preliminary interconnection assessment: where can the proposed load be connected, and what additional demand can the network accommodate?
For a given bus, this is quantified by its hosting capacity: the largest new load that neither creates nor worsens an overloaded line or a low voltage, both under normal operating conditions and under outages.
Hosting-capacity maps can be built with linear DC approximations, which are fast but neglect voltage, even though voltage constraints may become binding when large loads are connected to electrically weak regions of the network.
An AC map can be built instead by solving a Newton-Raphson power flow for every bus, every load size and every outage, which is computationally expensive.
It is proposed to use GENCO~\cite{genco} to solve most of these AC power flows, so that each bus needs only a few Newton-Raphson power flows.
Figure~\ref{fig:wf09} shows the workflow, which is run for each candidate bus.
Its inputs are the bus, the current operating point of the grid and a list of increasing load sizes, from 25 to 1{,}000\,MW (left box).
A subset of relevant contingencies (outages) is selected for each candidate bus, about eight out of the thousands possible, mainly those that a DC screen finds most likely to overload the lines that carry the new load, and those that a GENCO screen finds most likely to lower the voltage near the bus (second box).
GENCO then predicts the AC power-flow solution for every load size, with all lines in service and under each picked outage, and gives a first estimate of the hosting capacity: the largest load size that passes (blue box).
GENCO's power flows are approximate, so this largest load size is checked with Newton-Raphson power flows under the same outages: starting from it, the load is moved up while it passes and down while it fails, until the largest size that passes is found (AC check).
This size is the hosting capacity of the bus (right box).

\paragraph{Potential benefit compared to the classical approach.}
Compared with an AC map built from Newton-Raphson power flows alone, the proposed workflow solves most of the power flows with GENCO (blue box) and keeps Newton-Raphson only for the AC check, once GENCO has estimated the hosting capacity, which could make system-wide AC hosting-capacity assessments computationally tractable where a DC map is used today.
The AC check only needs to move the load far from GENCO's estimate when that estimate is wrong, so if GENCO becomes more accurate for a large load at one bus, the check would need fewer Newton-Raphson power flows.

\paragraph{Evidence so far and what must be improved.}
So far, the workflow has found the hosting capacity of every candidate bus of a synthetic 2{,}000-bus grid of Texas~\cite{birchfield2017synthetic}.
These results show why an AC alternative such as GENCO is needed: a DC calculation, even when it checks every single outage, gives a higher hosting capacity than the AC-checked one at 35\% of the buses, and at 360 of them the limit it misses involves voltage.
On 30 test cases where every load size and picked outage was also solved with Newton-Raphson, the workflow found the same hosting capacity in every case, with about 13 Newton-Raphson power flows per bus instead of about 100. When all outages were checked at ten of these buses, the estimated hosting capacity remained unchanged at nine of them.
How many Newton-Raphson power flows the AC check needs depends on how good GENCO's first estimate is: at 82\% of the buses, GENCO alone already finds the same hosting capacity as the AC check, so the check only confirms it, but at the 230 and 500\,kV buses, where no load was connected in the data GENCO was trained on, this is the case at only 58\%.
To show the benefit, the workflow should be timed against a fast classical search for the hosting capacity, such as bisection with Newton-Raphson power flows, on the same buses and computer, and tested on more operating points and on a real network.

\paragraph{Links.}
\begin{itemize}
  \item Submission: \href{https://huggingface.co/spaces/gridfm/genco-challenge/discussions/9}{\nolinkurl{huggingface.co/spaces/gridfm/genco-challenge/discussions/9}}
  \item Siting explorer: \href{https://huggingface.co/spaces/Bassant-Elsisi/genco-siting-explorer}{\nolinkurl{huggingface.co/spaces/Bassant-Elsisi/genco-siting-explorer}}
  \item Code, results and report: \href{https://huggingface.co/datasets/Bassant-Elsisi/genco-large-load-headroom}{\nolinkurl{huggingface.co/datasets/Bassant-Elsisi/genco-large-load-headroom}}
  \item Starting model: \href{https://huggingface.co/gridfm/genco-pf-contingency}{\nolinkurl{huggingface.co/gridfm/genco-pf-contingency}}
\end{itemize}

\subsection{Faster dynamic operating envelopes for households on four-wire low-voltage grids}
\label{sec:s13}
\emph{Ander Martinez Alonso (Vrije Universiteit Brussel; Technical University of Denmark), Evgenii Genov (Vrije Universiteit Brussel), and R\'emy Cleenwerck (Vrije Universiteit Brussel; Ghent University)}

\begin{figure}[t]
  \centering
  \includegraphics[width=\columnwidth]{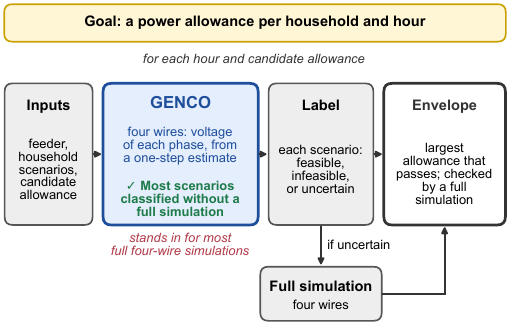}
  \caption{Proposed workflow, run for each hour and candidate allowance. A four-wire GENCO predicts the voltage of each phase in each household scenario. Scenarios are labeled as feasible, infeasible, or uncertain; only uncertain ones go to a full four-wire simulation. The largest allowance that passes is checked by a full simulation.}
  \label{fig:wf13}
\end{figure}

\paragraph{Idea.}
Distribution system operators are increasingly exploring alternatives to fixed connection limits, such as dynamic operating envelopes: for each household and each hour, a time-dependent limit (allowance) on additional power consumption or injection, for example to charge an electric vehicle or feed in from rooftop solar panels.
In Europe, low-voltage grids are predominantly four-wire systems, with three phases and a neutral.
Many homes are connected to only one phase, with the share varying widely between countries, and even three-phase connected homes contain mostly single-phase appliances.
As a result, the phases are loaded unevenly; one phase can drop below its voltage limit while another rises above it.
A model that treats the grid as balanced cannot see this: on the feeder studied here, not one allowance designed with a balanced model reached 95\% four-wire feasibility on fresh scenarios (0 of 1{,}687).
Each candidate allowance must therefore be checked with a full four-wire simulation, in many household scenarios and for every hour, which takes many simulations.
It is proposed to use a four-wire version of GENCO~\cite{genco}---using GENCO's architecture on the four-wire graph and trained from scratch without the pretrained GENCO weights---to classify most of these scenarios, so that only a few need a full simulation.
Figure~\ref{fig:wf13} shows the workflow, which is run for each hour and candidate allowance.
Its inputs are the feeder, a set of household scenarios for that hour and the candidate allowance (left box).
GENCO, rebuilt to represent each phase and the neutral and trained on this feeder, predicts the voltage of each phase as a correction to a cheap one-step four-wire estimate (blue box).
Each scenario is then labeled as feasible, infeasible, or uncertain (third box); only uncertain scenarios are sent to a full four-wire simulation (bottom box).
The envelope is the largest allowance that passes, and it is checked with a full simulation before it is given to the households (right box).

\paragraph{Potential benefit compared to the classical approach.}
Compared with checking every scenario with a full four-wire simulation, the proposed workflow classifies most scenarios using GENCO (blue box) and sends only the uncertain ones to the full simulation, which could make hourly envelopes for every household affordable.
Full simulations are needed only when GENCO is uncertain, so if GENCO becomes more accurate, fewer scenarios would be uncertain, and fewer full simulations would be needed.

\paragraph{Evidence so far and what must be improved.}
So far, on one benchmark feeder with 200 households, over 36 days of 2024, the four-wire GENCO sends 5.8\% of the 2{,}968 tested grid states to a full simulation, against 35.8\% for the one-step four-wire estimate alone, without incorrectly classifying any infeasible test state as feasible.
GENCO's phase information is what makes this work: screens based on a balanced model, including a balanced GENCO, send 63\% of the states to a full simulation.
However, a classical iterative four-wire calculation, which repeats the one-step estimate until convergence, is about 80 times more accurate than the four-wire GENCO and sends only 0.1\% of the states to a full simulation.
The case for GENCO therefore rests on it being much faster than this iterative calculation, which has not been measured yet; this is a first step, and the pipeline built with GENCO leaves room for improvement.
To show the benefit, the workflow should be timed against the iterative calculation on the same states and computer, and tested on other feeders.

\paragraph{Links.}
\begin{itemize}
  \item Submission: \href{https://huggingface.co/spaces/gridfm/genco-challenge/discussions/13}{\nolinkurl{huggingface.co/spaces/gridfm/genco-challenge/discussions/13}}
  \item Code: \href{https://github.com/ujohn33/genco-dynamic-envelopes}{\nolinkurl{github.com/ujohn33/genco-dynamic-envelopes}}
\end{itemize}

\subsection{Better bids in electricity markets under tight deadlines}
\label{sec:s06}
\emph{Zihao Li and Jingrui He (University of Illinois Urbana-Champaign)}

\begin{figure}[t]
  \centering
  \includegraphics[width=\columnwidth]{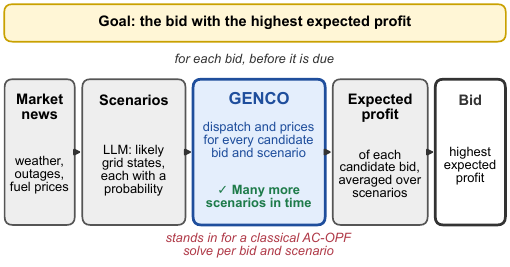}
  \caption{Proposed workflow for electricity-market bidding under uncertainty, incorporating real electricity market mechanisms. A large language model converts market news into grid scenarios with probabilities. For each candidate bid and scenario, GENCO predicts electricity dispatch and prices. These predictions inform the selection of the bid with the highest estimated expected profit within the bidding deadline.}
  \label{fig:wf06}
\end{figure}

\paragraph{Idea.}
In an electricity market, each generator submits a supply offer (bid) specifying price and quantity, and the market operator then runs an optimal power flow to determine generator dispatch and market-clearing prices. To choose a good bid, a generator has to estimate its profit for each bid it might submit. This profit depends on the state of the grid, which is uncertain, as weather, outages, fuel prices, and a range of other factors can all change it.
Ideally, an AC-OPF can be solved for every candidate bid and every likely state of the grid. However, it takes many solves to estimate the expected profit within a short bidding deadline.
It is proposed to use GENCO~\cite{genco} for the prediction, so that many more grid states can be evaluated within the short bidding deadline.
Figure~\ref{fig:wf06} shows the workflow for each bid.
Its input is the latest market news, such as reports of a heat wave, an outage or a fuel-price change (left box).
A large language model reads this news and turns it into a set of likely grid states, called scenarios, each associated with an estimated probability (second box).
GENCO, fine-tuned on market cases, then predicts the dispatch and market prices for every candidate bid and every scenario (blue box): dispatch is obtained directly by approximating OPF solutions, while market prices are estimated using an additional prediction head operating on GENCO's learned internal representations of the grid.
From these, the expected profit of each candidate bid is computed by averaging over the scenarios (fourth box), and the bid with the highest expected profit is submitted (right box).

\paragraph{Potential benefit compared to the classical approach.}
Compared with solving an AC-OPF for every candidate bid and scenario, the proposed workflow uses one GENCO prediction for each (blue box). This would enable an electricity generator to take many more scenarios into account before the deadline, and choose a better bid accordingly.
The quality of the bid rests on GENCO's predictions of dispatch and prices. If they become more accurate, the bid would come closer to the one that an accurate OPF solution for every scenario would give.

\paragraph{Evidence so far and what must be improved.}
So far, the workflow has been simulated and tested on the IEEE 118-bus grid~\cite{babaeinejadsarookolaee2019pglib}, split into five generating companies, in 110 market states built from real Texas load data and events such as heat waves and outages.
With half a second per bid, the bid chosen with GENCO loses on average 0.09\% of the best possible expected profit, against 0.86\% for the bid chosen with AC-OPF, because GENCO evaluates many more scenarios in that time (about 128 GENCO-solved scenarios against 2 AC-OPF-solved scenarios per bid in the full workflow).
GENCO ran on one GPU and AC-OPF on 16 CPU cores, so this comparison also depends on the hardware.
The same approach was also applied to bidding by several competing generators, to testing market rules against the abuse of market power, and to deciding when to allow planned outages.
In future work, the workflow should be tested on larger and more diverse grids, with more realistic market conditions to further validate its effectiveness and scalability.

\paragraph{Links.}
\begin{itemize}
  \item Submission: \href{https://huggingface.co/spaces/gridfm/genco-challenge/discussions/6}{\nolinkurl{huggingface.co/spaces/gridfm/genco-challenge/discussions/6}}
  \item Code: \href{https://github.com/Violet24K/GENCO_TO_THE_MOON}{\nolinkurl{github.com/Violet24K/GENCO_TO_THE_MOON}}
  \item Models: \href{https://huggingface.co/Violet24K/GENCO_TO_THE_MOON}{\nolinkurl{huggingface.co/Violet24K/GENCO_TO_THE_MOON}}
  \item Demo: \href{https://claude.ai/artifact/CPDyJnDgaoNLra9358dLrG}{\nolinkurl{claude.ai/artifact/CPDyJnDgaoNLra9358dLrG}}
\end{itemize}

\section{Conclusion}
\label{sec:conclusion}

\paragraph{Beyond solver emulation.}
The 36 submissions to the GridFM Challenge show that participants explored a wide variety of ideas for using OpenGridFM and GENCO on tasks beyond simply emulating classical power-flow or optimal power-flow solvers.

\paragraph{Common design patterns.}
Two common design patterns emerge across the five workflows examined in Section~\ref{sec:ideas}.
First, GENCO is rarely used as a standalone drop-in replacement for classical solvers; instead, most teams embed it in hybrid workflows where physics checks, repair steps, or classical fallbacks ensure feasibility (Sections~\ref{sec:s20}, \ref{sec:s09}, and~\ref{sec:s13}).
Second, other workflows place GENCO inside an outer search or decision loop, using its fast batched inference or differentiability to recover unknown grid parameters from imperfect measurements or to evaluate far more scenarios before an operational deadline (Sections~\ref{sec:s12} and~\ref{sec:s06}).

\paragraph{What remains to be shown.}
At the same time, these workflows remain early ideas, and the same gaps recur across the evidence so far.
Establishing where grid foundation models deliver a clear practical advantage over classical approaches will require testing on more realistic, non-synthetic utility grids, comparing against strong and fair classical baselines, measuring end-to-end runtimes on comparable hardware~\cite{donnot2026benchmark}, and isolating the model's contribution from that of the surrounding algorithm.

\paragraph{Outlook.}
Realizing the practical value of grid foundation models requires moving beyond benchmark accuracy on steady-state calculations to validated downstream workflows.
With all 36 challenge entries and the OpenGridFM framework openly available, we invite researchers, utilities, and developers across the GridFM.org community to build on this shared foundation, close these evaluation gaps, and turn early prototypes into trusted tools for grid planning and operations.

\section*{Acknowledgements}

The authors thank every team that took part in the GridFM Challenge with GENCO, sponsored by GridFM.org, and congratulate them on the quality and range of their entries.

\textbf{Warm congratulations go to the winning team}, Ander Martinez Alonso, Evgenii Genov and R\'emy Cleenwerck (Vrije Universiteit Brussel, Ghent University and Technical University of Denmark), for \emph{GENCO meets the neutral wire: four-wire dynamic operating envelopes for low-voltage grids}, winner of the Grand Prize, \textbf{and to the four runners-up}: Carmine Delle Femine et al.\ (Vicomtech and University of the Basque Country), Kehan Liu (independent), Weijie Xia (Delft University of Technology) and Khuzaima Aziz (Polisense AI).

The participants, in the order of their entries on \href{https://huggingface.co/spaces/gridfm/genco-challenge/discussions}{Hugging Face}, are:
Bin Huang (independent, PowerUp);
Yueyuan Huang (independent);
Th\'eotime Coudray (Universit\'e de Versailles Saint-Quentin-en-Yvelines, UMI SOURCE);
Zihao Li and Jingrui He (University of Illinois Urbana-Champaign);
Alireza Shooshtari (Catalonia Institute for Energy Research, IREC);
Kehan Liu (independent);
Bassant Elsisi (University of Houston);
Khuzaima Aziz (Polisense AI);
blucca (independent);
Weijie Xia (Delft University of Technology);
Ander Martinez Alonso, Evgenii Genov and R\'emy Cleenwerck (Vrije Universiteit Brussel, Ghent University and Technical University of Denmark);
Oriol Hinojo;
Joel Domingues Oliveira;
Muhammad Abdillah (Universitas Pertamina);
Rafael Pissinati de Souza and Leonardo Pilarski (University of Tr\'as-os-Montes and Alto Douro, Unesp, IFRO and INESC TEC);
Meiyi Li (Louisiana State University);
Julian Oelhaf and Changhun Kim (Friedrich-Alexander-Universit\"at Erlangen-N\"urnberg);
Carmine Delle Femine, Leire Garin Atxaga, Asier Diaz-Iglesias, Juan Pablo Maroto Herrera, Ane Miren Florez-Tapia, Marco Quartulli and Izaro Goienetxea Urkizu (Vicomtech, BRTA and University of the Basque Country);
Ioannis Tsantilas (National Technical University of Athens);
Larissa Herrmann (participating individually);
ngwalarauko10 (independent);
Mat\'ias Ag\"uero-Soto (Grid Overture);
Bikash Sah (University of Siegen);
Marco Obermeier (Julius-Maximilians-Universit\"at W\"urzburg and Weihenstephan-Triesdorf University of Applied Sciences);
Junjie Yin;
Jing Qi (Georgia Institute of Technology);
Muhammad Sarwar (Iowa State University) and Muhammad Rizwan (Pakistan Institute of Engineering and Applied Sciences);
Caleb Lu and Xiao Liu (Georgia Institute of Technology);
Sarnavi Mahesh (VITO);
Mohammad Hassan Sohan Ajini and Abdorasoul Ghasemi (Coventry University);
Peder Falkman (Solid Soup);
Waquar Kaleem (Pennsylvania State University);
Mazin Al-Mahrouqi (The Ohio State University);
Ioannis Karampinis and Christos Doudesis (Technical University of Denmark);
Carlo Siebenschuh and Brian Hsu (University of Chicago and Argonne National Laboratory);
and Harpreet Sethi (NVIDIA, participating individually).

This work was partially supported by the U.S. Department of Energy through the Office of Critical Minerals and Energy Innovation (CMEI), Integrated Energy Systems Office (IESO), under Award Number 54805, and through the Office of Electricity under the Genesis Mission, Work Authorization CC-480015-26.

{\footnotesize
\bibliographystyle{unsrt}
\bibliography{refs}

\begin{thebibliography}{1}

\bibitem{hamann2024foundation}
Hendrik~F. Hamann, Blazhe Gjorgiev, Thomas Brunschwiler, Leonardo S.~A.
  Martins, Alban Puech, Anna Varbella, Jonas Weiss, Juan Bernabe-Moreno,
  Alexandre~Blondin Mass{\'e}, Seong~Lok Choi, Ian Foster, Bri-Mathias Hodge,
  Rishabh Jain, Kibaek Kim, Vincent Mai, Fran{\c{c}}ois Mirall{\`e}s, Martin
  De~Montigny, Octavio Ramos-Lea{\~n}os, Hussein Supr{\^e}me, Le~Xie,
  El-Nasser~S. Youssef, Arnaud Zinflou, Alexander Belyi, Ricardo~J. Bessa,
  Bishnu~Prasad Bhattarai, Johannes Schmude, and Stanislav Sobolevsky.
\newblock Foundation models for the electric power grid.
\newblock {\em Joule}, 8(12):3245--3258, 2024.

\bibitem{puech2025gridfmdatakit}
Alban Puech, Matteo Mazzonelli, Celia Cintas, Tamara~R. Govindasamy, Mangaliso
  Mngomezulu, Jonas Weiss, Matteo Ba{\`u}, Anna Varbella, Fran{\c{c}}ois
  Mirall{\`e}s, Kibaek Kim, Le~Xie, Hendrik~F. Hamann, Etienne Vos, and Thomas
  Brunschwiler.
\newblock gridfm-datakit-v1: A {Python} library for scalable and realistic
  power flow and optimal power flow data generation.
\newblock arXiv preprint arXiv:2512.14658, 2025.

\bibitem{genco}
Alban Puech, Matteo Mazzonelli, Tamara~R. Govindasamy, Mangaliso Mngomezulu,
  H{\'e}ctor Maeso-Garc{\'\i}a, Thomas Tolhurst, Javad Bayazi, Ali Moeini,
  Naomi Simumba, Celia Cintas, David Nelischer, Romeo Kienzler, Jonas Weiss,
  Anna Varbella, Florian D{\"o}rfler, Gabriela Hug, Martin Mevissen, Juan
  Bernab{\'e}-Moreno, Fran{\c{c}}ois Mirall{\`e}s, Hendrik~F. Hamann, Etienne
  Vos, and Thomas Brunschwiler.
\newblock {GENCO} -- a unified neural solver embedded in a development
  framework for steady-state grid analysis.
\newblock arXiv preprint arXiv:2608.09921, 2026.

\bibitem{birchfield2017synthetic}
Adam~B. Birchfield, Ti~Xu, Kathleen~M. Gegner, Komal~S. Shetye, and Thomas~J.
  Overbye.
\newblock Grid structural characteristics as validation criteria for synthetic
  networks.
\newblock {\em IEEE Transactions on Power Systems}, 32(4):3258--3265, July
  2017.

\bibitem{teixeira1992tap}
P.~A. Teixeira, S.~R. Brammer, W.~L. Rutz, W.~C. Merritt, and J.~L. Salmonsen.
\newblock State estimation of voltage and phase-shift transformer tap settings.
\newblock {\em IEEE Transactions on Power Systems}, 7(3):1386--1393, August
  1992.

\bibitem{babaeinejadsarookolaee2019pglib}
Sogol Babaeinejadsarookolaee, Adam Birchfield, Richard~D. Christie, Carleton
  Coffrin, Christopher DeMarco, Ruisheng Diao, Michael Ferris, St{\'e}phane
  Fliscounakis, Scott Greene, Renke Huang, C{\'e}dric Josz, Roman Korab,
  Bernard Lesieutre, Jean Maeght, Terrence W.~K. Mak, Daniel~K. Molzahn,
  Thomas~J. Overbye, Patrick Panciatici, Byungkwon Park, Jonathan Snodgrass,
  Ahmad Tbaileh, Pascal Van~Hentenryck, and Ray Zimmerman.
\newblock The power grid library for benchmarking {AC} optimal power flow
  algorithms.
\newblock arXiv preprint arXiv:1908.02788, 2019.

\bibitem{donnot2026benchmark}
Benjamin Donnot, Sami Tazi, Eva Boguslawski, and Nourredine Henka.
\newblock Benchmarking {CPU}, {GPU}, and {ML} power-flow solvers from 14 to
  70,000 buses.
\newblock arXiv preprint arXiv:2610.27930, 2026.

\end{thebibliography}
}

\clearpage
\appendix
\section[Running the Challenge and Lessons Learnt for Future Editions]{\raggedright Running the Challenge and Lessons Learnt for Future Editions}
\label{app:challenge}

\paragraph{Format and participation.}
The challenge opened on 2~October 2026---four weeks before the 6th GridFM Conference in Porto---and closed on 25~October 2026 (AoE), four days before the winner announcement at the closing session on 30~October 2026.
Rather than running a single-day, on-site hackathon, the event was held remotely over three weeks and was open worldwide to individuals and teams---including participants not attending the conference---maximizing reach and avoiding timezone barriers, while excluding IBM-affiliated entrants.
Entries were posted publicly on a Hugging Face Space without prior registration.
Keeping entry friction low attracted 36 submissions, exceeding expectations for an open-ended prompt where teams had to formulate their own problem.
However, the absence of registration left turnout unknown until the deadline: only 18 entries had been posted by the evening before the AoE close, and 58\% of all 36 submissions arrived in the final 24 hours.
Public visibility during the submission window allowed later teams to read and build on or contrast with earlier entries, though it may also have encouraged participants to hold back their posts until the final day.
Although organizers announced daily monitoring of a dedicated question thread, not a single technical question was posted.
This likely reflects the documentation of the OpenGridFM repositories and checkpoints, as well as participants' use of AI coding assistants (explicitly noted in several submissions), which lowered the barrier to troubleshooting and enabled teams to build complete prototypes, visuals, and reproducible codebases within three weeks.

\paragraph{Open-ended design and trade-offs.}
Leaving the task open-ended, with no fixed leaderboard metric, required less upfront effort to design benchmark datasets and scoring scripts and allowed participants to surface unexpected workflows and model failure modes.
To calibrate expectations on write-up structure and technical depth, the organizers published an example entry on contingency analysis alongside five optional starter directions; while this helped guide submission format, it may also have anchored topic choice (10 of the 36 entries focused on resilience, contingencies, and extreme weather).
The trade-off shifted directly to evaluation: without a quantitative benchmark, comparing heterogeneous entries depended entirely on human reviewing and required substantially more jury effort at the close of the challenge.
In addition, open-ended judging forced jurors to weigh fundamentally different kinds of contributions against one another: methodological extensions of GENCO, end-to-end applications, and diagnostic studies.

\paragraph{Reviewing at scale.}
To evaluate all 36 entries within the four days between the deadline and the conference reveal, a jury of seven members was assembled from institutions participating in OpenGridFM and GridFM.org (IBM Research, ETH Zurich, National Technical University of Athens, Delft University of Technology, Stony Brook University and Brookhaven National Laboratory, Hydro-Qu\'ebec, and INESC TEC).
Assignments paired jurors with minimal overlap, ensured no submission received two jurors from the same organization (IBM), and enforced conflict-of-interest exclusions.
Jurors evaluated entries independently, \textbf{without using LLMs}, based solely on the public written posts, code, figures, and demos, with no live pitches.
In Round~1, each juror reviewed 10 to 11 submissions (72 reviews in total, two per entry) within roughly two days, scoring each from 1 to 5 on the five equally weighted criteria.
Scoring calibration varied noticeably across jurors: per-juror mean totals ranged from 14.6 to 21.9 out of 25, and the absolute difference between the two reviews of the same entry averaged 4.5 points (median 4, maximum 11, with 13 of 36 entries differing by 6 points or more).
To mitigate this variance and evaluate the leading entries on a common footing, Round~2 had all seven jurors independently rank the top five finalists from 1 to 5 to select one Grand Prize winner and four runners-up.
Four of the five finalists received at least one first-place vote, and the winning entry received four of seven first-place votes.
At the closing session in Porto, the winning team was invited on stage for a one-minute, slide-free pitch without being told in advance that they had won.

\paragraph{Improvements for future editions.}
Three changes could strengthen future editions.
First, separating submissions into distinct tracks---such as \emph{downstream applications} versus \emph{model audits, robustness, and tooling}---would avoid scoring foundational diagnostics (11 of the 36 entries here) against end-to-end applications.
Second, closing submissions at least a week before the conference would give jurors time to inspect codebases and verify technical claims in depth.
Third, clearer guidelines on classical baselines and matched-hardware runtime comparisons would make practical-advantage claims easier to evaluate.
In practice, however, supplying shared inference hardware to all teams is costly, and defining a single fair timing protocol beyond standalone power flow or optimal power flow is difficult because workflows differ in solver choices, tolerances, and iterative repair steps.

\end{document}